\documentclass[letterpaper]{article}
\usepackage{aaai2027}
\nocopyright
\usepackage[hyphens]{url}
\usepackage{graphicx}
\usepackage{natbib}
\usepackage{caption}
\usepackage{booktabs}
\usepackage{amsmath}

\title{RISC-3D: Reconstructing Interactive 3D Scenes from Real-World Captures}

\author{
    Fengyi Chen\textsuperscript{\rm 1},
    Zhitao Wang\textsuperscript{\rm 1},
    Ziheng Ji\textsuperscript{\rm 1},
    Feng Qiu\textsuperscript{\rm 2,\rm 3},\\
    Wenguo Hou\textsuperscript{\rm 2,\rm 3},
    Xiaoran Wang\textsuperscript{\rm 2,\rm 3},
    Ming Yang\textsuperscript{\rm 1},
    Tong Qin\textsuperscript{\rm 1}\corresponding
}
\affiliations{
    \textsuperscript{\rm 1}Shanghai Jiao Tong University\quad
    \textsuperscript{\rm 2}Xiaomi Robotics\\
    \textsuperscript{\rm 3}Beijing Key Laboratory of Intelligent Driving Foundation Models and Simulation\\
    \{joeey, qintong\}@sjtu.edu.cn
}

\begin{document}
\maketitle

\begin{abstract}
3D Gaussian Splatting (3DGS) enables photorealistic reconstruction of
real-world spaces, making it a promising environment for training robot
policies in their deployment settings. However, a 3DGS scene is a single static field with no
separable objects, collision geometry, or articulated joints; it can be
rendered, but not simulated. We present RISC-3D, a framework that converts a
metric-scale, multi-room 3DGS reconstruction into an interactive simulation
scene. Its core principle is that an object's physical role determines how it
is reconstructed and placed back into the scene. An agentic parser segments
object instances and assigns each a rigid, articulated, or built-in role.
Rigid objects are generatively completed and anisotropically rescaled to their
measured extents. Articulated objects are rebuilt part by part at their
measured size, preserving joint anchors and motion ranges, while built-in
cabinetry is reconstructed in place on its host wall. A support-aware contact
stage then resolves interpenetration and floating between objects, and the
final scenes are exported to MJCF and USD. On 7 captured multi-room scenes,
RISC-3D recovers 83\% of annotated objects with a mean translation error of
5.29\,cm, while 98.1\% of reconstructed objects rest stably under gravity in
simulation. Similar performance holds on 10 public InteriorGS scenes, with
4.34\,cm translation error and 98.3\% stability. Manipulation policies
fine-tuned in three RISC-3D scenes transfer zero-shot to a real robot with
60\% average success.
\end{abstract}

\begin{links}
    \link{Project}{https://mlpchenxl.github.io/risc-3d/}
\end{links}

\section{Introduction}
Training a robot policy for a specific home or workplace can require thousands
of interactions that are impractical and potentially unsafe in an
occupied space. Simulation offers a scalable alternative~\citep{habitat,isaacgym}.
Site-specific transfer depends on how faithfully the simulator preserves
the target environment's task-relevant structure: metric layout, object
dimensions and poses, collision geometry, and articulated doors and drawers.
Casual 3DGS captures~\citep{kerbl3dgs} supply a room's appearance
and metric layout at little cost but deliver them as one static field;
authored simulators supply the missing physics while replacing captured
instances with generic assets~\citep{ai2thor,procthor}. We study how to convert
a casual indoor capture into an interactive simulation scene retaining
captured instances and their metric layout.

Three obstacles separate a captured 3DGS from an interactive scene.
\textbf{Physical structure}: the field carries no independent instances,
joints, collision geometry, or support relations, and removing an instance
exposes unobserved floor and baked-in shadow. \textbf{Constraint
compatibility}: rigid objects tolerate per-axis metric fitting, whereas the
same transform can shift articulated anchors and shorten authored motion
ranges; built-in cabinetry cannot be isolated as free-standing.
\textbf{Physical assembly}: independently rebuilt assets can interpenetrate,
float, or drift from captured poses when composed.

\begin{figure*}[t]
\centering
\includegraphics[width=0.95\textwidth]{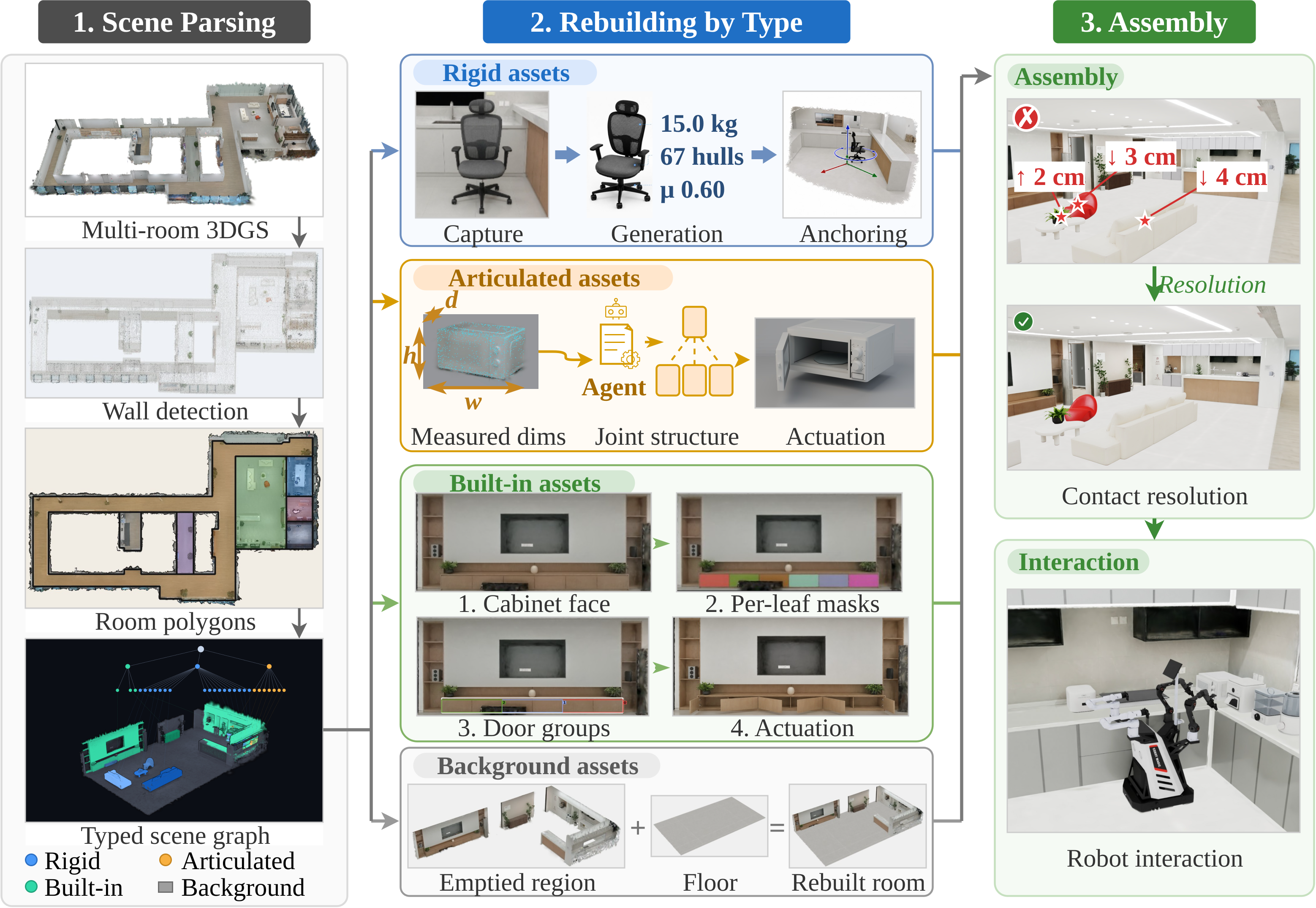}
\caption{RISC-3D parses a metric multi-room 3DGS capture, routes instances by
role (rigid, articulated, built-in), and performs support-aware assembly for
MJCF/USD export. In the legend, Rigid groups static and dynamic parser roles;
Background is recomposed content, not a fifth role.}\label{fig:overview}
\end{figure*}

Prior work addresses complementary subsets. Retrieval-and-replace
systems populate inferred layouts with library assets~\citep{litereality,acdc,
metascenes}, sacrificing captured-instance correspondence. 3DGS decomposition
preserves observed foreground appearance~\citep{gaussiangrouping,gaga,
instascene}, but generally stops before physical reconstruction.
Direct-conversion systems move closer to simulation~\citep{video2game,
vid2sim,gase}: SimRecon~\citep{simrecon} assembles rigid objects, while
DRAWER~\citep{drawer} reconstructs planar cabinet doors and drawers.
HoloScene jointly optimizes geometry, appearance, and physical relations from
a single video~\citep{holoscene}, whereas feedforward generators such as
SceneGen~\citep{scenegen} produce a scene from one image without
simulation-ready physics. RISC-3D
instead begins from a metric multi-room 3DGS and routes its metric evidence by
physical role, retaining captured-instance appearance while covering both
free-standing and built-in articulation.

RISC-3D follows one principle: an object's physical role determines how it is
reconstructed and placed in the scene (Fig.~\ref{fig:overview}). Our
agentic parser recovers instances and assigns four roles (static, dynamic,
articulated, built-in), routing rigid assets to completion plus anisotropic
anchoring, articulated assets to yaw-and-translation anchoring, and built-ins
to in-place facade rebuilding. Removing foreground Gaussians and regenerating
the floor as Gaussians yields a furniture-free background without holes;
support-aware contact resolution composes all bodies in one metric frame for
MJCF/USD export, jointly targeting \emph{capture fidelity} (appearance,
dimensions, poses) and \emph{object interactivity} (independent bodies,
stable assembly, executable joints).

\noindent\textbf{Contributions.}
RISC-3D contributes (1) end-to-end conversion from a metric multi-room
3DGS capture to MJCF/USD scenes with independently simulable bodies over a
recomposed background; (2) role-conditioned reconstruction answering all three
obstacles: agentic parsing for physical structure, role-specific rebuilding
(completion plus metric anchoring for rigid objects, observation-conditioned
generation with kinematics-preserving placement for articulated objects, and
in-place procedural built-ins) for constraint compatibility, and support-aware
contact resolution for physical assembly; and (3) multi-level evaluation from
parsing and capture fidelity to physical function and real-robot deployment.
On 7 self-captured scenes, RISC-3D matches 83\% of annotated objects and
sweeps 24 of 27 non-built-in joints collision-free; 10 InteriorGS
scenes~\citep{sage3d,interiorgs} reach 94.3\% non-built-in sweep. Three
fine-tuned policies transfer zero-shot to a real robot at 60\% average
success.

\section{Related Work}

\noindent\textbf{Real-to-sim reconstruction.}
Retrieval-and-replace methods infer room layout and fit library assets to
RGB-D scans or images~\citep{litereality,metascenes,acdc}; code-generation
methods emit editable scene programs~\citep{codeasroom}. Reconstruction and
generation pipelines recover completed meshes from video, 3DGS, or
images~\citep{instascene,dprecon,gen3dsr,simrecon,rescene}. Part-level reconstruction
assembles primitive-based rigid and articulated scenes and estimates
kinematics~\citep{partlevel}; GASE, RialTo, SplatSim, and RoboGSim build real-to-sim twins for policy
learning~\citep{gase,rialto,splatsim,robogsim}, mainly on tabletop or
single-scene setups without multi-room built-ins; IGFuse~\citep{igfuse} and
3DGS--physics couplings~\citep{simanything,gsworld} target object interaction
or Gaussian dynamics. DRAWER reconstructs cabinet articulation, REACT3D articulates openable
parts of static scene geometry, HoloScene jointly models appearance and
physical relations, and SceneGen generates a full scene from a single image
in one feedforward pass~\citep{drawer,react3d,holoscene,scenegen}. Unlike
single-treatment pipelines, RISC-3D starts from a metric multi-room 3DGS and
routes rigid, free-standing articulated, and built-in instances under
role-specific metric constraints.

\noindent\textbf{Object digitization and articulation.}
Single-image generation produces closed meshes in canonical
frames~\citep{sam3d}, while CAD systems retrieve and align library models or
category priors~\citep{roca,kpred,catre}. Ditto and PARIS recover object articulation from multi-state
observations~\citep{ditto,paris}, while URDFormer, Real2Code, and
Articulate-Anything infer it from images or video~\citep{urdformer,real2code,
articulateanything}; Articraft generates part-and-joint programs without
input-verified revisions~\citep{articraft}. RISC-3D adds measured-dimension
conditioning and per-iteration appearance verification against the capture,
anchoring articulated assets without post-hoc scaling while allowing per-axis
scaling for rigid instances.

\noindent\textbf{Physical consistency and parsing.}
PhyScene imposes collision and reachability constraints on generated
layouts~\citep{physcene}; SimuScene, REST3D, and SPARCS couple physics
feedback with single-image or cluttered-scene
estimation~\citep{simuscene,rest3d,sparcs}; RISC-3D starts from a
reconstructed layout and resolves support and contact after rebuilding. 3DGS segmentation lifts 2D
masks into Gaussian identities~\citep{gaussiangrouping,gaga}. Adjacent parsing
routes use point-cloud detection~\citep{spatiallm}, instance
segmentation~\citep{snap}, or one-pass 2D-mask projection~\citep{sam2object};
our agentic parser instead verifies open-vocabulary proposals across views and
uses physical-role labels to drive reconstruction and assembly.

\section{Method}

\subsection{Problem Setting}\label{sec:overview}
RISC-3D takes a metric, gravity-aligned 3DGS reconstruction $\mathcal{G}$ and
transfers the scale already present in the capture; video-only
reconstructions first require one scene-level scale and gravity calibration. The output is
$\mathcal{S}=\langle L,\{o_i\}\rangle$, where $L$ contains room geometry and
fixed architecture, and each instance $o_i$ carries visual and collision
geometry, a world transform, physical priors, and a support relation. Its
Gaussians follow the same transform as its simulated body.

The parser assigns four roles. Static and dynamic instances are single rigid
bodies that differ in mobility; articulated instances retain joints and
limits; built-in instances merge their shell into $L$ while exporting
openable parts. The pipeline recovers structure, parses and types instances,
rebuilds each by role, and assembles them.

\subsection{Scene Structure}\label{sec:structure}
Room structure supplies the reference for regional parsing, contextual
typing, and collision handling. Under top-down projection, vertical walls
form high-density ridges; we importance-sample Gaussians by opacity and scale
into a normalized density map and predict room polygons with a RoomFormer-style
network~\citep{roomformer} to partition the field and wall boundaries.

Structure recovery is an enabling stage rather than our contribution.
Because its errors propagate, a wall-line tool permits seconds-per-room
correction; subsequent conversion remains automatic. We estimate the floor
from the low-elevation band with widest horizontal support and convert walls
and floors into fixed collision geometry. Details are in Appendix~\ref{app:structure}.

\subsection{Agentic Parsing and Scene-Graph Typing}\label{sec:seg}
To recover instance boundaries and physical semantics, the agentic parser
combines role-dependent views, proposal--mask verification, visibility-aware
lifting, and contextual typing.

\noindent\textbf{Observation and verification.}
Free-standing objects can be isolated and orbit-rendered, whereas
wall-adjacent systems cannot be separated from the architecture or observed
from behind. For interior regions, we remove points near structural surfaces
and over-cluster the remainder only to obtain candidate views; touching
objects are left for image-space parsing. Wall-adjacent regions instead
receive overlapping frontal and oblique in-room views. Both regimes then
share a fixed propose--verify--critique procedure.

All VLM stages use GPT-5.5 with high reasoning effort. It selects clear views,
proposes open-vocabulary categories and instance counts, and invokes
SAM~3~\citep{sam3} to verify masks while dropping unsupported or structural
labels. The VLM then critiques mask overlays for omissions and mislabels;
failed checks trigger bounded re-verification before resolving duplicates and
part--whole relations.

\noindent\textbf{Visibility-aware lifting and typing.}
Verified masks are projected into 3D with the stored cameras. A point votes
only when its projected and rendered depths agree, preventing occluded
surfaces from receiving foreground labels. Depth-consistent majority voting
assigns labels, giving contested overlap points to the smaller supported label
so small objects are not absorbed into supports; clustering then separates
instances and reconciles counts.

The scene graph nests instances under rooms and assigns each of four roles
from category and spatial context. Thus, an openable cabinet is articulated
when free-standing but built-in when embedded in a wall; room doors remain
articulated and are located through their doorways. Built-in is a routing
role: its shell becomes architecture while leaves and drawers remain
actuated. Static and dynamic instances share the rigid path but differ in
mobility. A typing error degrades conservatively: an articulated object typed
as rigid remains loadable but loses articulation. Prompting, voting, and
typing rules are in Appendix~\ref{app:parsing}.

\subsection{Rebuilding Objects by Type}\label{sec:digit}
Segmented observations are partial but metric, whereas generated assets are
complete but may have arbitrary scale and pose. Role conditioning reconciles
the two while preserving each role's functional invariants: a rigid mesh
remains one rigid body after anisotropic scaling, so metric size can be
imposed after completion; an articulated asset additionally carries joint
axes, origins, and limits whose relation to its geometry can change under the
same transform; and a built-in asset is constrained by its facade and
surrounding architecture, making free-standing completion ill-posed. Each
route optimizes only compatible variables: yaw, translation, and per-axis
scale for rigid objects; yaw and translation for articulated assets; and facade-plane
panels for built-ins.

\noindent\textbf{Rigid objects: generate, then anchor.} Static and dynamic
instances share one path. A VLM selects a clear orbit view and synthesizes an
occlusion-free image constrained to preserve visible structure.
SAM~3D~Objects~\citep{sam3d} converts it into a closed mesh and object
Gaussians in a non-metric canonical frame. We anchor both representations to
the segmented metric points using
\begin{equation}
T(p)=R_z(\theta)\,\mathrm{diag}(s_x,s_y,s_z)\,p+t,
\label{eq:transform}
\end{equation}
where $R_z(\theta)$ is yaw, $t$ is translation, and $(s_x,s_y,s_z)$ set the
three metric dimensions. Roll and pitch are assumed zero, not recovered.
Independent scales correct single-image dimension distortions.
Complementary initializers~\citep{kissmatcher,fpfh,teaser} generate
candidates, which bounded refinement ranks by residual; the selected
transform is shared by the mesh and Gaussians. CoACD~\citep{coacd} supplies
convex collision proxies. VLM estimates initialize mass, material, and
friction, while inertia follows from the transformed mesh.

\noindent\textbf{Articulated objects: avoid post-scaling.}
Deterministic per-axis post-scaling can alter authored joint parameters
(Table~\ref{tab:ablation}(c)). Let $S=\mathrm{diag}(s_x,s_y,s_z)$ with pivot $c$. Consistent scaling maps
anchor $o\!\mapsto\!c+S(o-c)$, axis $u\!\mapsto\!Su/\|Su\|$, and prismatic
travel $v\!\mapsto\!Sv$, keeping revolute limits fixed---thus displacing anchors
and shortening prismatic ranges.

We therefore extend Articraft~\citep{articraft} into an
observation-conditioned generator. Oriented dimensions measured from the
segmented points enter as generation context, and an appearance-verification
loop we add revises each candidate until its part structure and appearance
agree with the frontal observation (Fig.~\ref{fig:artic_free}). Anchoring then places the verified asset
in the observed joint state by estimating only yaw and translation; we
deliberately avoid post-hoc per-axis scaling. Room doors
use the fitted doorway rather than surface registration; the observed leaf
determines hinge side, pose, and opening angle. Low-confidence quantities
keep default states rather than unsupported estimates.

\noindent\textbf{Built-in cabinetry: rebuilt in place.} Built-in cabinetry
cannot be isolated from its wall. We render its face as an orthographic
elevation and parse it in two passes: first into semantic bands, then into
single doors, paired doors, and drawers with hinge sides and pairings.
Projecting masks onto the fitted facade plane yields metric world-frame
quadrilaterals. A procedural generator creates the static shell and
independently actuated parts, baking front textures from the capture and
inferring compatible material for unobserved cavities.

\noindent\textbf{Background recomposition.}
We remove instance Gaussians from each region. Because furniture-covered
floors contain unobserved areas and baked shadows, an image editor produces a
furniture-free tileable texture matched to the original top view, which is
rasterized into floor Gaussians clipped to the room polygon. Rebuilt shells
replace original built-in Gaussians while movable parts stay independent;
Gaussians supply appearance and walls/floors supply collision geometry.
Implementation details are in Appendix~\ref{app:rebuild}.

\subsection{Physical Assembly}\label{sec:assembly}
Independent anchoring can leave objects floating, penetrating, or sunk into
supports. RISC-3D applies minimal corrections to restore contact coherence
while preserving observed poses. A support graph links each object to the
floor or a larger object below it and orders corrections bottom-up.

\emph{Support snapping} seats each object on its support; the \emph{XY
contact solver} then separates residual penetration along contact normals,
moving objects only in the horizontal plane, within their support footprints,
at snapped heights. Walls, room doors, built-ins, and static instances remain
fixed. Solver settings are in Appendix~\ref{app:assembly}. Finally, RISC-3D composes architecture, background Gaussians, and
all bodies in the shared frame and exports MJCF/USD. Because separation can
reduce penetration by sacrificing pose fidelity, evaluation reports both
residual penetration and assembly-induced shift, together with empirical
gravity stability (Sec.~\ref{sec:phys}).

\section{Experiments}\label{sec:experiments}
We evaluate capture fidelity (appearance and metric pose) and interactivity
(assembly, articulation, and robot use), testing whether
(Q1) parsing recovers routable instances, (Q2) role-conditioned rebuilding
preserves appearance and pose, (Q3) assembled assets settle and actuate, and
(Q4) converted scenes support robot training.

\begin{table}[t]
\centering
\small
\setlength{\tabcolsep}{0.5pt}
\begin{tabular*}{\columnwidth}{@{\extracolsep{\fill}}lcccccc@{}}
\toprule
& \multicolumn{3}{c}{Full frame} & \multicolumn{3}{c}{GT foreground} \\
\cmidrule(lr){2-4}\cmidrule(l){5-7}
Method & PSNR$\uparrow$ & SSIM$\uparrow$ & LPIPS$\downarrow$
& PSNR$\uparrow$ & SSIM$\uparrow$ & LPIPS$\downarrow$ \\
\midrule
Code-as-Room                  &  7.95 & 0.591 & 0.691 &  8.30 & 0.545 & 0.752 \\
SceneGen
                              &  7.94 & 0.531 & 0.682 &  7.38 & 0.420 & 0.796 \\
HoloScene$^{\dagger}$
                              & 10.40 & 0.685 & 0.652 & 11.81 & 0.496 & 0.691 \\
SimRecon$^{\ddagger}$
                              &  8.28 & 0.564 & 0.675 &  7.95 & 0.480 & 0.825 \\
\textbf{RISC-3D (Ours)}       & \textbf{19.71} & \textbf{0.883} & \textbf{0.218}
                              & \textbf{15.29} & \textbf{0.668} & \textbf{0.508} \\
\midrule
\emph{Objects only}           & 12.29 & 0.777 & 0.524 & 14.91 & 0.627 & 0.567 \\
\emph{Background only}        & 17.71 & 0.877 & 0.249 & 12.08 & 0.625 & 0.651 \\
\bottomrule
\end{tabular*}
\caption{Full-frame and GT-foreground PSNR/SSIM/LPIPS on 7 scenes under shared
annotated target masks. Italic rows are diagnostic controls removing background
or targets; bold marks the best complete system, and superscripts denote
supplied stages (Sec.~\ref{sec:data}).}
\label{tab:appearance}
\end{table}

\begin{figure*}[t]
\centering
\includegraphics[width=\textwidth]{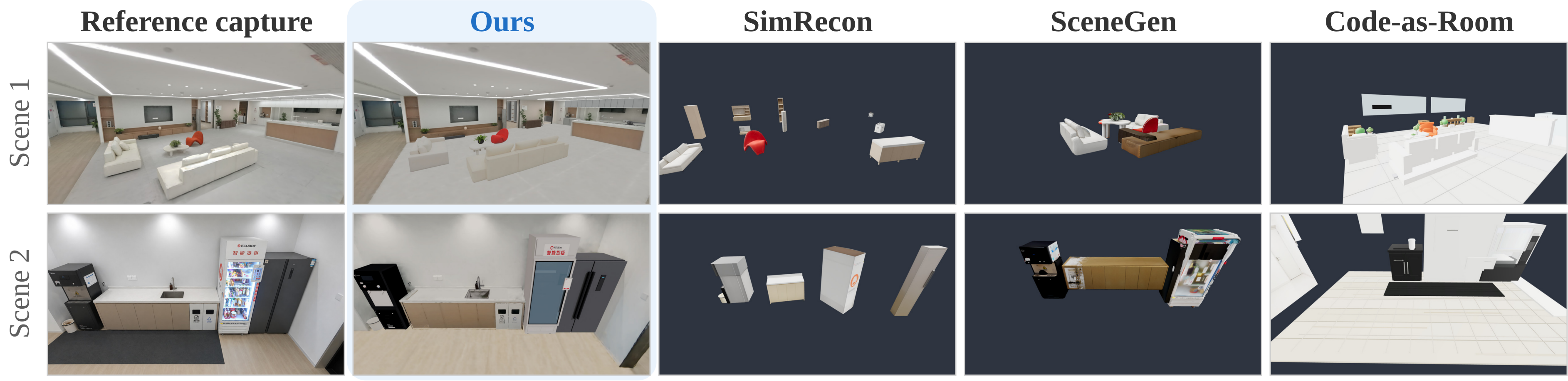}
\caption{Qualitative comparison from shared camera viewpoints on two
evaluation scenes. RISC-3D retains the principal instances and their
relative placement, while baselines omit, replace, or displace visible
objects.}
\label{fig:scene-compare}
\end{figure*}

\subsection{Evaluation Protocol}\label{sec:data}
\noindent\textbf{Datasets.}
Parsing baselines are compared on 9 scenes: 2 annotated metric 3DGS scenes from
InteriorGS~\citep{sage3d,interiorgs}, excluded from structure-predictor
training, and 7 multi-room scenes we captured with a LiDAR-equipped device,
retaining frames, camera poses, metric scale, and gravity. The 7 self-captured
\emph{evaluation scenes} carry the primary scene-level evaluations, and expanding the InteriorGS set to 10 held-out scenes tests full-pipeline generalization; pose ground truth
uses category- and size-stratified manual oriented boxes. Unlike ScanNet~\citep{scannet}, which is mostly single-room without native
3DGS, InteriorGS provides multi-room 3DGS with 3D box labels.

\noindent\textbf{Baselines.}
Scene conversion is compared with Code-as-Room, SceneGen, HoloScene, and
SimRecon through their native interfaces; the systems differ in how much of
each is public. Code-as-Room~\citep{codeasroom} runs its full code from a
top-down view per room. SceneGen~\citep{scenegen} also runs its full code
from a single image per room; because it requires per-object masks, we
annotate them manually so that it receives its intended input.
We run SimRecon's released code unchanged~\citep{simrecon}, filling only its
unavailable asset-generation stage with SAM~3D~Objects~\citep{sam3d} as in
RISC-3D. For HoloScene~\citep{holoscene}, released components are used,
reproducing only unavailable recognition and segmentation from the paper.
Parsing is compared with SpatialLM~\citep{spatiallm}, SNAP~\citep{snap}, and
SAM2Object~\citep{sam2object} in each method's intended input format;
DRAWER~\citep{drawer} is the qualitative built-in comparison.

\noindent\textbf{Metrics.}
Appearance follows SimRecon's evaluation metrics~\citep{simrecon}: PSNR,
channel-averaged SSIM, and LPIPS on full frames and inside one shared
reference mask $M$; PSNR derives from RGB MSE, and masked SSIM/LPIPS average
their spatial maps within $M$. Parsing uses precision, recall, and
matched-pair mIoU. Pose reports matched-pair center translation, per-axis
dimension error relative to annotated size, yaw difference, and 3D OBB IoU
(Tables~\ref{tab:structure}(b) and \ref{tab:ablation}(a)). A joint passes
\emph{sweep} if it actuates through its full range in simulation without
collision; Table~\ref{tab:ablation}(c)'s reference-range test and
Table~\ref{tab:function}(b)'s deployed sweep use different cohorts
(see Appendix~\ref{app:protocol}).

\begin{table}[!tb]
\centering
\small
\setlength{\tabcolsep}{4pt}
\begin{tabular*}{\columnwidth}{@{\extracolsep{\fill}}lccc@{}}
\toprule
\multicolumn{4}{@{}l}{\textbf{(a) Instance parsing: all 9 scenes}} \\
\midrule
Method & P\,$\uparrow$ & R\,$\uparrow$ & mIoU\,$\uparrow$ \\
\midrule
SpatialLM                & 0.181 & 0.404 & 0.576 \\
SNAP                     & 0.350 & 0.298 & 0.634 \\
SAM2Object               & 0.124 & 0.489 & 0.533 \\
\textbf{RISC-3D (Ours)}  & \textbf{0.904} & \textbf{0.831} & \textbf{0.833} \\
\bottomrule
\end{tabular*}

\medskip
\begin{tabular*}{\columnwidth}{@{\extracolsep{\fill}}lccccc@{}}
\toprule
\multicolumn{6}{@{}l}{\textbf{(b) Metric pose: 7 evaluation scenes}} \\
\midrule
Method & Match & Trans. & Dim. & Yaw & IoU \\
       & (\%)$\uparrow$ & (cm)$\downarrow$ & (\%)$\downarrow$
       & ($^\circ$)$\downarrow$ & $\uparrow$ \\
\midrule
\textbf{RISC-3D} & 83 & 5.29 & 12.8 & 3.9 & 0.62 \\
\bottomrule
\end{tabular*}
\caption{Parsing and pose. (a) All 9 scenes (2 InteriorGS, 7 self-captured)
under one protocol; one-to-one matches use IoU$\geq0.25$, and mIoU is 3D
OBB IoU over matched pairs. (b) The 7 self-captured scenes; pose is measured
post-assembly in the capture frame without alignment, conditional on match
rate (163/196 objects).}
\label{tab:structure}
\end{table}

\noindent\textbf{Implementation.}
All RISC-3D runs use one parameter setting; after room recovery, conversion
through the XY contact solver is automatic. Annotation, failure rules,
hardware/software, protocol, and extended quantitative details are in Appendices~\ref{app:protocol}--\ref{app:cost};
code, prompts, captures, and scenes will be released.

\subsection{Capture Fidelity}\label{sec:appearance}
Each method renders identical cameras and resolution against captured frames
withheld from 3DGS optimization; metrics average views then scenes. $M$ is the
union of all visible annotated targets and is shared across methods, so
omissions remain errors. Nonmetric outputs receive only one scene-level similarity alignment. Full scores include background
(RISC-3D: retained Gaussians; HoloScene: reconstructed; Code-as-Room: generated; others: empty).

Table~\ref{tab:appearance} separates native full-frame fidelity from fidelity
inside shared foreground masks. RISC-3D leads the complete systems in both
groups. The background-only control shows that retained background contributes
strongly to full-frame similarity, particularly SSIM. Yet adding reconstructed
targets improves masked PSNR by 3.21\,dB and LPIPS by 0.143. Against the
strongest complete baseline in each FG column, RISC-3D improves
PSNR/SSIM/LPIPS by 3.48\,dB/0.123/0.183; its objects-only diagnostic also
leads every baseline. Figure~\ref{fig:scene-compare} shows the visual
differences. Compositing the four baselines' objects onto RISC-3D's retained 3DGS background
yields only 10.60--12.19\,dB foreground PSNR.

\begin{table}[!t]
\centering
\small
\setlength{\tabcolsep}{2pt}
\begin{tabular*}{\columnwidth}{@{\extracolsep{\fill}}lcccc@{}}
\toprule
\multicolumn{5}{@{}l}{\textbf{(a) Rigid anchoring (21 objects)}} \\
\midrule
\shortstack[l]{Configuration\\\strut} & \shortstack{IoU\,$\uparrow$\\\strut}
  & \shortstack{Trans.\,$\downarrow$\\(cm)} & \shortstack{Dim.\,$\downarrow$\\(\%)}
  & \shortstack{Yaw\,$\downarrow$\\($^\circ$)} \\
\midrule
Unit generated scale & 0.305 & 10.40 & 61.5 & 8.5 \\
$+$ Isotropic scale  & 0.572 &  8.25 & 13.5 & 5.9 \\
\textbf{$+$ Per-axis fit} & \textbf{0.668} & \textbf{5.64} &
  \textbf{7.9} & \textbf{4.1} \\
\bottomrule
\end{tabular*}

\vspace{2pt}
\begin{tabular*}{\columnwidth}{@{\extracolsep{\fill}}lcccc@{}}
\toprule
\multicolumn{5}{@{}l}{\textbf{(b) Physical assembly (5 rooms)}} \\
\midrule
\shortstack[l]{Configuration\\\strut} & \shortstack{Pen.\,$\downarrow$\\(mm)}
  & \shortstack{$\leq$5\,mm\\(\%)$\uparrow$}
  & \shortstack{Settled\\(\%)$\uparrow$}
  & \shortstack{Settled$+$sup.\\(\%)$\uparrow$} \\
\midrule
Anchors only          & 13.45 & 67.8 & 95.2 & 93.9 \\
$+$ Support snapping  &  8.92 & 74.6 & 97.6 & 97.0 \\
\textbf{$+$ XY contact solver} &
  \textbf{4.17} & \textbf{88.1} & \textbf{97.6} & \textbf{100.0} \\
\bottomrule
\end{tabular*}

\vspace{2pt}
\begin{tabular*}{\columnwidth}{@{\extracolsep{\fill}}lccc@{}}
\toprule
\multicolumn{4}{@{}l}{\textbf{(c) Articulated post-scaling (9 assets; 21 joints)}} \\
\midrule
\shortstack[l]{Configuration\\\strut} &
  \shortstack{Seg.-AABB\\resid.\,$\downarrow$ (\%)}
  & \shortstack{Ref.-range\\cov.\,$\uparrow$}
  & \shortstack{Anchor $\Delta$\,$\downarrow$\\(mm)} \\
\midrule
\textbf{No post-scale (ours)} & 14.49 & \textbf{21/21} & -- \\
Per-axis post-scale &  0.00 & 16/21 & 57.02 \\
\bottomrule
\end{tabular*}

\vspace{2pt}
\begin{tabular*}{\columnwidth}{@{\extracolsep{\fill}}llcc@{}}
\toprule
\multicolumn{4}{@{}l}{\textbf{(d) Parser ablations (5 rooms; 60 references)}} \\
\midrule
Removed component & Metric & Full & Ablated \\
\midrule
Contextual typing & Routed recall & \textbf{47/60} & 38/60 \\
Depth consistency & F1/mIoU & \textbf{79.3/94.8} & 62.1/73.8 \\
Reconciliation & F1/mIoU & \textbf{79.3/94.8} & 71.8/88.9 \\
Critique loop & Matched (interior) & \textbf{20/21} & 19/21 \\
\bottomrule
\end{tabular*}
\caption{Controlled diagnostics. Panels (a,b,d) use a fixed five-room subset of
one self-captured evaluation scene. (a) fits 21 rigid objects (yaw: $n{=}10$)
with Eq.~\eqref{eq:transform}: generated scale kept as is, isotropic, or per-axis scale.
(b) tests 59 objects (42 movable; 33 support-evaluable, denominators for
percentages); Pen.\ is mean max non-floor penetration, Settled requires
terminal rest after 8\,s, and $+$sup.\ also retains intended support. (c) tests 9
assets (21 of 27 evaluated non-built-in joints): closed-state AABB residual to
segmentation, generated-asset reference-range coverage, and anchor
displacement. (d) uses paired removals against 60 manual PLY segments;
Hungarian matches use 3D point-set IoU$\geq$0.25 (distinct from
Table~\ref{tab:structure}'s OBB IoU). Routed recall counts references both
matched and correctly typed. Typing becomes category-only; critique reruns
five interior clusters (21 references) with perimeter frozen. Bold marks
adopted settings (thresholds in Appendices~\ref{app:assembly}--\ref{app:protocol}).}
\label{tab:ablation}
\end{table}

\begin{figure*}[t]
\centering
\includegraphics[width=\textwidth]{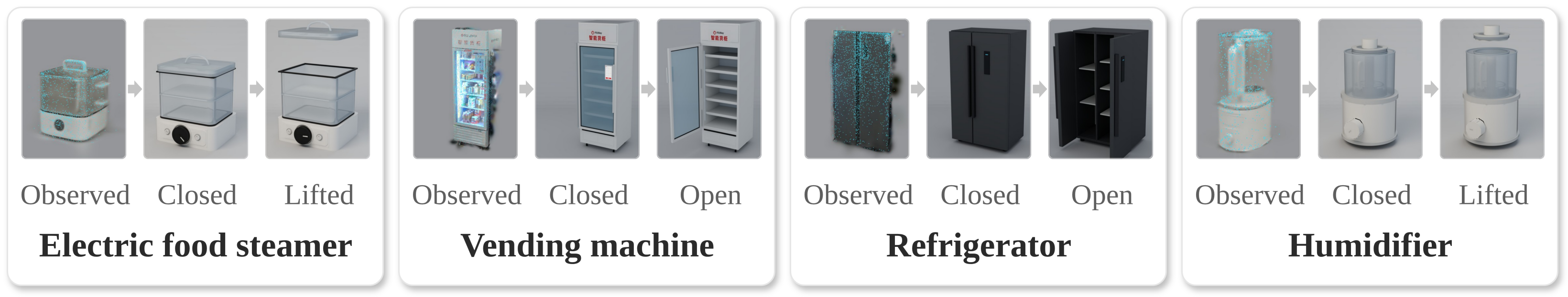}
\caption{Free-standing articulated reconstructions. From left to right:
observed points, the verified reconstruction in its closed state, and the
same asset with its joint actuated. The last view reveals moving parts that
were not visible in the capture.}
\label{fig:artic_free}
\end{figure*}

\subsection{Parsing and Metric Pose}\label{sec:parsing}\label{sec:pose}
Across 9 scenes, RISC-3D leads all parsing baselines on every metric,
including a $+0.554$ precision margin
(Table~\ref{tab:structure}(a)). On 7 evaluation scenes it matches 83\% of
annotated objects; Table~\ref{tab:structure}(b) pairs coverage with conditional
errors so a small predicted subset cannot hide omissions. Pose is scored in
the capture frame; baselines without comparable metric outputs are not ranked.
Under scene-level similarity alignment, baseline match rate and translation
error (\%/cm) are 43.4/132.5 (SimRecon), 74.5/132.8 (HoloScene), 27.0/186.8
(Code-as-Room), and 16.3/279.3 (SceneGen).

\subsection{Component Ablations}\label{sec:ablation}
On 21 rigid objects, per-axis versus isotropic fitting raises IoU from 0.572
to 0.668 and lowers translation/dimension error from 8.25 to 5.64\,cm and
13.5\% to 7.9\% (Table~\ref{tab:ablation}(a)). On unrounded values, paired changes are $+0.096$ [0.022, 0.171] IoU,
2.60 [0.90, 5.01]\,cm, and 5.53 [1.10, 10.02] points; yaw improves
1.8 [0.0, 3.6]$^\circ$ on 10 objects, with an interval spanning zero.

On 59 objects, the XY contact solver lowers penetration from 13.45 to
4.17\,mm and
raises the $\leq$5\,mm count from 40/59 to 52/59
(Table~\ref{tab:ablation}(b)). Settling changes from
40/42 to 41/42 and support-retaining settlement from 31/33 to 33/33;
support snapping is intermediate.

With all else fixed, panel (c) post-scales the same 9
dimension-conditioned assets. Seg.-AABB residual (not manual OBB accuracy)
falls from 14.49\% to zero by construction, but anchors move 57.02\,mm and
reference-range coverage falls from 21/21 to 16/21. A 24-configuration/joint
self-collision test remains 17/21 at $\leq$5\,mm added penetration: scaling
shortens five prismatic ranges without adding collisions, consistent with
$v\!\to\!Sv$ (Sec.~\ref{sec:digit}). Since generation already targets measured
dimensions, post-scaling perturbs the generated kinematics; this panel tests
internal kinematic preservation rather than real-world joint accuracy.
On 20 ArtVIP objects~\citep{artvip} with ground-truth joints, rest-state
Chamfer distance (CD) drops from 0.049 (vanilla Articraft) to 0.041
(appearance verification), 0.029 (dimension conditioning), and 0.018 (both);
opened-state CD improves from 0.061 to 0.026.

Panel (d) shows that category-only routing misroutes all seven built-ins and
lowers recall from 47/60 to 38/60, since built-in status depends on context.
Removing depth consistency costs 17.1 F1/21.0 mIoU points; removing
reconciliation costs 7.5/5.9. Critique changes only one match on 21 interior
references (F1 $-$4.8), placing verification weight on typing and lifting.
Replacing GPT-5.5 with open-weight Qwen3.8-27B yields 45/60 routed recall and
78.4\% F1.

\begin{figure}[t]
\centering
\includegraphics[width=\columnwidth]{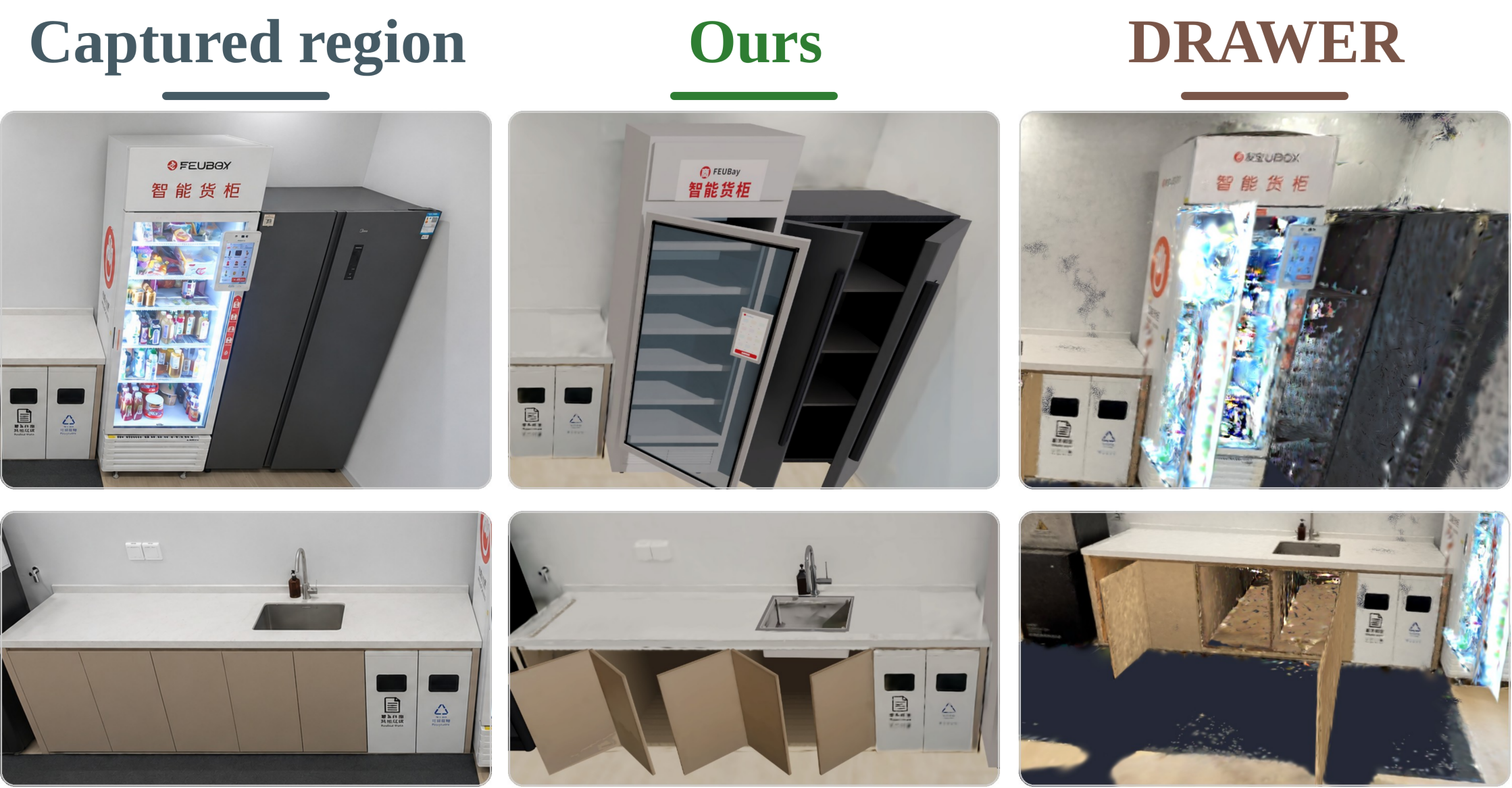}
\caption{Wall-adjacent articulation. RISC-3D distinguishes free-standing
appliances from built-in cabinetry, rebuilding the former as independent
articulated objects and the latter in place on the wall. DRAWER's direct
reconstructions show geometric and appearance defects.}
\label{fig:built-in-compare}
\end{figure}

\begin{figure}[t]
\centering
\includegraphics[width=0.80\columnwidth]{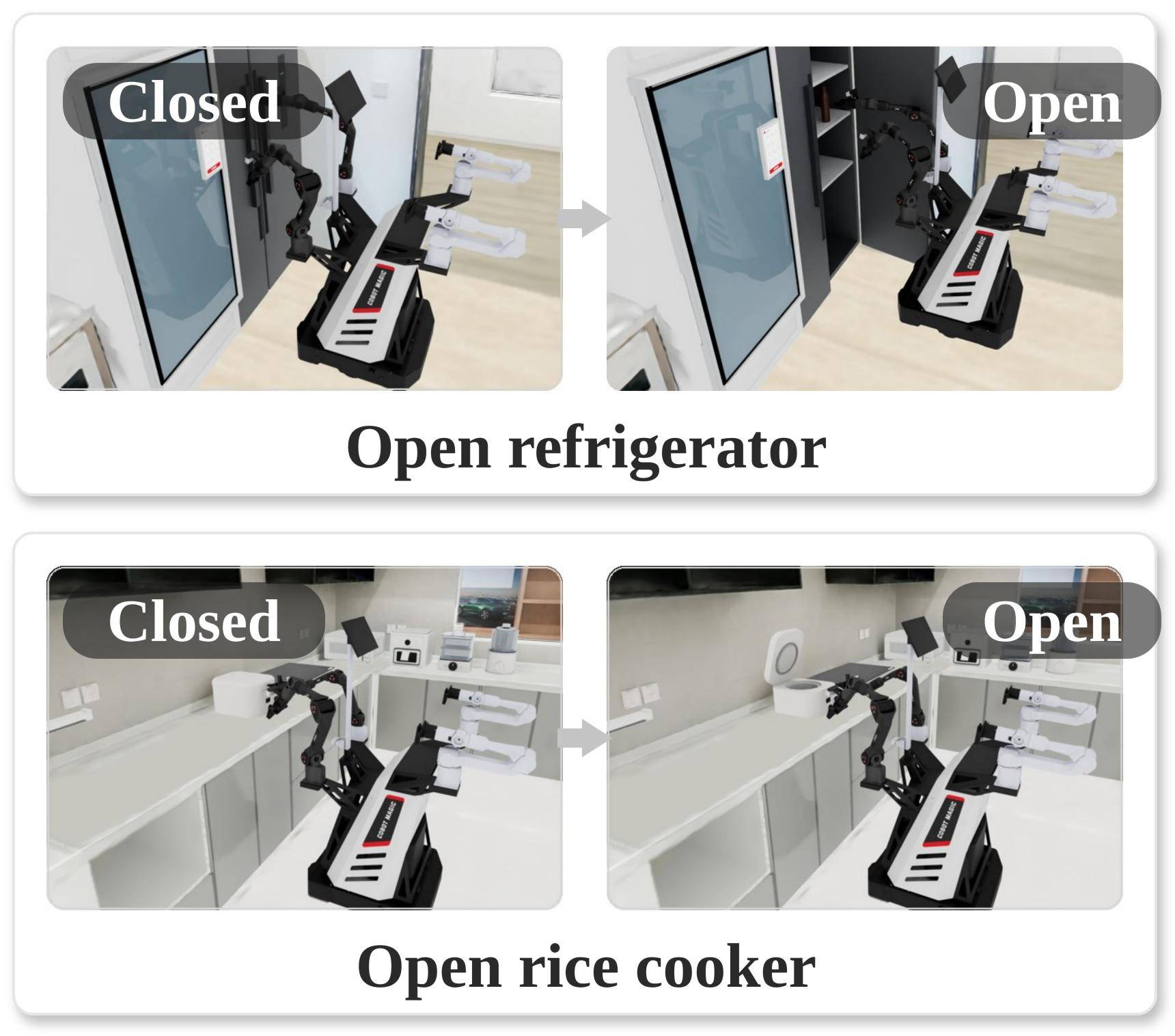}
\caption{Simulated robot interactions in converted rooms: before/after pairs actuate
generated refrigerator and rice-cooker joints.}
\label{fig:qual}
\end{figure}

\subsection{Articulation and Physical Function}
\label{sec:artic}\label{sec:phys}
Figures~\ref{fig:artic_free}--\ref{fig:built-in-compare} show free-standing
and wall-adjacent articulation. RISC-3D matches observed appearance and
dimensions and separates moving leaves cleanly; DRAWER~\citep{drawer} shows
visible defects in the two wall-adjacent cases. Native interfaces differ and
expose no comparable metric-frame outputs, so this is a qualitative case
comparison. Figure~\ref{fig:qual} shows simulated robot interaction with generated assets, and Table~\ref{tab:function} reports functional tests.

\begin{table}[!tb]
\centering
\small
\setlength{\tabcolsep}{2pt}
\begin{tabular*}{\columnwidth}{@{\extracolsep{\fill}}lccc@{}}
\toprule
\multicolumn{4}{@{}l}{\textbf{(a) Built-in articulation (3 evaluation rooms)}} \\
\midrule
Configuration & Leaf\,(\%)$\uparrow$ & Hinge\,(\%)$\uparrow$ & Sweep\,(\%)$\uparrow$ \\
\midrule
\textbf{RISC-3D} & 95.9 (70/73) & 97.0 (65/67) & 94.3 (66/70) \\
\bottomrule
\end{tabular*}

\vspace{2pt}
\begin{tabular*}{\columnwidth}{@{\extracolsep{\fill}}lcccc@{}}
\toprule
\multicolumn{5}{@{}l}{\textbf{(b) Physical outcomes (7 evaluation scenes)}} \\
\midrule
\shortstack[l]{Configuration\\\strut} & \shortstack{Penet.\,$\downarrow$\\(mm)} & \shortstack{Shift\,$\downarrow$\\(cm)}
       & \shortstack{Stable\,$\uparrow$\\(\%)} & \shortstack{Sweep\,$\uparrow$\\(\%)} \\
\midrule
\textbf{RISC-3D} & 2.2 & 4.7 & 98.1 & 88.9 \\
\bottomrule
\end{tabular*}
\caption{Automatic-system outcomes. (a) Three built-in-rich rooms: Leaf
(recovered/annotated openable leaves), Hinge (correct side among evaluable
recovered leaves), Sweep (deployed pass rate). (b) Scene-mean residual penetration and
assembly-induced shift over 7 scenes; Stable is object-level terminal rest
(153/156), and Sweep covers 27 non-built-in joints.}
\label{tab:function}
\end{table}

Built-in leaf recovery, hinge side, and sweep each exceed 94\%
(Table~\ref{tab:function}(a)); counting missing leaves as failures, 66/73
(90.4\%) sweep end to end. The two hinge errors still sweep, whereas four
correct-hinge leaves fail sweep, separating the failure modes.
Table~\ref{tab:function}(b) extends the frozen system to all 7 evaluation
scenes, whereas Table~\ref{tab:ablation} reports controlled diagnostics on
the fixed five-room subset. Both Settled and Stable require terminal rest;
only Table~\ref{tab:ablation} tests support retention. Sweep verifies
collision-free executability rather than real-world joint accuracy.
In MuJoCo, the four baselines yield 21.7--61.9\% stability, 24--114\,mm
penetration, and zero free-standing joints. Across all 15 free-standing
articulated objects (33 joints), missing 1 and routing 2 occluded as rigid
gives 24/33 (72.7\%) end-to-end sweep. On 10 InteriorGS scenes (62 rooms, 898
objects), RISC-3D attains 87.7\%/84.1\% parsing precision/recall, 4.34\,cm
translation error, 98.3\% stability, and 94.3\% non-built-in sweep.

\noindent\textbf{Sim-to-real policy transfer.}
After task-specific $\pi_{0.5}$~\citep{pi05} fine-tuning on 50 converted-scene
teleoperation demonstrations, we deploy without real-world adaptation.
Ten simulation/real trials per task yield 90\%/80\% (chair pushing),
70\%/40\% (air-fryer basket), and 80\%/60\% (pick-and-place), for
80\%/60\% macro-averages. These 30 real trials demonstrate downstream feasibility rather than comparative superiority over alternative scene sources. Without fine-tuning, pretrained $\pi_{0.5}$ achieves 0/30 real successes;
baseline reconstructions cannot host demonstration collection, lacking an
executable air-fryer joint and omitting the tabletop targets.

\section{Conclusion}
RISC-3D converts a frozen 3DGS into a robot-ready room by routing rigid,
articulated, and built-in assets under role-specific metric constraints into
one frame. Across 7 captured and 10 InteriorGS scenes, assets preserve position, settle under gravity, and sweep non-built-in joints; on captured scenes, they also preserve appearance and support zero-shot sim-to-real transfer of fine-tuned policies.

\noindent\textbf{Limitations and future work.}
Unobserved surfaces, interiors, mechanisms, and physical parameters
rely on generative or VLM priors. RISC-3D requires metric scale and gravity,
excludes tilted or toppled objects, propagates upstream errors, and fixes
deformables (curtains, bedding, rugs, foliage), requiring material and
rest-shape estimation plus soft-body export.

\section*{Acknowledgments}
This work was supported by the National Natural Science Foundation of China
(Grant No.~62403312).

{\small\bibliography{refs}}

\begin{thebibliography}{58}
\providecommand{\natexlab}[1]{#1}

\bibitem[{Ardelean, {\"O}zer, and Egger(2025)}]{gen3dsr}
Ardelean, A.; {\"O}zer, M.; and Egger, B. 2025.
\newblock {Gen3DSR}: Generalizable {3D} Scene Reconstruction via Divide and
  Conquer from a Single View.
\newblock In \emph{Proc. {3DV}}, 616--626.

\bibitem[{Black et~al.(2025)Black, Brown, Darpinian, Dhabalia, Driess, Esmail,
  Equi, Finn, Fusai, Galliker, Ghosh, Groom, Hausman, Ichter, Jakubczak, Jones,
  Ke, LeBlanc, Levine, Li-Bell, Mothukuri, Nair, Pertsch, Ren, Shi, Smith,
  Springenberg, Stachowicz, Tanner, Vuong, Walke, Walling, Wang, Yu, and
  Zhilinsky}]{pi05}
Black, K.; Brown, N.; Darpinian, J.; Dhabalia, K.; Driess, D.; Esmail, A.;
  Equi, M.~R.; Finn, C.; Fusai, N.; Galliker, M.~Y.; Ghosh, D.; Groom, L.;
  Hausman, K.; Ichter, B.; Jakubczak, S.; Jones, T.; Ke, L.; LeBlanc, D.;
  Levine, S.; Li-Bell, A.; Mothukuri, M.; Nair, S.; Pertsch, K.; Ren, A.~Z.;
  Shi, L.~X.; Smith, L.; Springenberg, J.~T.; Stachowicz, K.; Tanner, J.;
  Vuong, Q.; Walke, H.; Walling, A.; Wang, H.; Yu, L.; and Zhilinsky, U. 2025.
\newblock {$\pi_{0.5}$}: a Vision-Language-Action Model with Open-World
  Generalization.
\newblock In \emph{Proc. {CoRL}}, 17--40.

\bibitem[{Carion et~al.(2026)Carion, Gustafson, Hu, Debnath, Hu, Suris
  Coll-Vinent, Ryali, Alwala, Khedr, Huang, Lei, Ma, Guo, Kalla, Marks, Greer,
  Wang, Sun, R{\"a}dle, Afouras, Mavroudi, Xu, Wu, Zhou, Momeni, Hazra, Ding,
  Vaze, Porcher, Li, Li, Kamath, Cheng, Doll{\'a}r, Ravi, Saenko, Zhang, and
  Feichtenhofer}]{sam3}
Carion, N.; Gustafson, L.; Hu, Y.-T.; Debnath, S.; Hu, R.; Suris Coll-Vinent,
  D.; Ryali, C.; Alwala, K.~V.; Khedr, H.; Huang, A.; Lei, J.; Ma, T.; Guo, B.;
  Kalla, A.; Marks, M.; Greer, J.; Wang, M.; Sun, P.; R{\"a}dle, R.; Afouras,
  T.; Mavroudi, E.; Xu, K.; Wu, T.-H.; Zhou, Y.; Momeni, L.; Hazra, R.; Ding,
  S.; Vaze, S.; Porcher, F.; Li, F.; Li, S.; Kamath, A.; Cheng, H.~K.;
  Doll{\'a}r, P.; Ravi, N.; Saenko, K.; Zhang, P.; and Feichtenhofer, C. 2026.
\newblock {SAM} 3: Segment Anything with Concepts.
\newblock In \emph{Proc. {ICLR}}, 138846--138923.

\bibitem[{Chen et~al.(2024)Chen, Walsman, Memmel, Mo, Fang, Fox, and
  Gupta}]{urdformer}
Chen, Q.; Walsman, A.; Memmel, M.; Mo, K.; Fang, A.; Fox, D.; and Gupta, A.
  2024.
\newblock {URDFormer}: A Pipeline for Constructing Articulated Simulation
  Environments from Real-World Images.
\newblock In \emph{Proc. {RSS}}.

\bibitem[{Chen et~al.(2026)Chen, Chu, Gleize, Liang, Sax, Tang, Wang, Guo,
  Hardin, Li, Lin, Liu, Ma, Sagar, Song, Wang, Yang, Zhang, Doll{\'a}r,
  Gkioxari, Feiszli, and Malik}]{sam3d}
Chen, X.; Chu, F.-J.; Gleize, P.; Liang, K.~J.; Sax, A.; Tang, H.; Wang, W.;
  Guo, M.; Hardin, T.; Li, X.; Lin, A.; Liu, J.-W.; Ma, Z.; Sagar, A.; Song,
  B.; Wang, X.; Yang, J.; Zhang, B.; Doll{\'a}r, P.; Gkioxari, G.; Feiszli, M.;
  and Malik, J. 2026.
\newblock {SAM} {3D}: {3Dfy} Anything in Images.
\newblock In \emph{Proc. {CVPR}}, 7220--7232.

\bibitem[{Dai et~al.(2017)Dai, Chang, Savva, Halber, Funkhouser, and
  Nie{\ss}ner}]{scannet}
Dai, A.; Chang, A.~X.; Savva, M.; Halber, M.; Funkhouser, T.; and Nie{\ss}ner,
  M. 2017.
\newblock {ScanNet}: Richly-Annotated {3D} Reconstructions of Indoor Scenes.
\newblock In \emph{Proc. {CVPR}}, 5828--5839.

\bibitem[{Dai et~al.(2025)Dai, Wong, Jiang, Wang, Gokmen, Zhang, Wu, and
  Li}]{acdc}
Dai, T.; Wong, J.; Jiang, Y.; Wang, C.; Gokmen, C.; Zhang, R.; Wu, J.; and Li,
  F.-F. 2025.
\newblock Automated Creation of Digital Cousins for Robust Policy Learning.
\newblock In \emph{Proc. {CoRL}}, 4912--4943.

\bibitem[{Deitke et~al.(2022)Deitke, VanderBilt, Herrasti, Weihs, Salvador,
  Ehsani, Han, Kolve, Farhadi, Kembhavi, and Mottaghi}]{procthor}
Deitke, M.; VanderBilt, E.; Herrasti, A.; Weihs, L.; Salvador, J.; Ehsani, K.;
  Han, W.; Kolve, E.; Farhadi, A.; Kembhavi, A.; and Mottaghi, R. 2022.
\newblock {ProcTHOR}: Large-Scale Embodied {AI} Using Procedural Generation.
\newblock In \emph{Proc. {NeurIPS}}, volume~35, 5982--5994.

\bibitem[{G{\"u}meli, Dai, and Nie{\ss}ner(2022)}]{roca}
G{\"u}meli, C.; Dai, A.; and Nie{\ss}ner, M. 2022.
\newblock {ROCA}: Robust {CAD} Model Retrieval and Alignment from a Single
  Image.
\newblock In \emph{Proc. {CVPR}}, 4012--4021.

\bibitem[{Gupta et~al.(2026)Gupta, Wang, Saunders, RoyChowdhury, Singh, and
  Jiang}]{snap}
Gupta, A.; Wang, H.; Saunders, C.; RoyChowdhury, A.; Singh, H.; and Jiang, H.
  2026.
\newblock {SNAP}: Towards Segmenting Anything in Any Point Cloud.
\newblock In \emph{Proc. {3DV}}, 1660--1669.

\bibitem[{Hu et~al.(2026)Hu, Li, Zhou, Liu, Wen, Su, Li, and Wang}]{igfuse}
Hu, W.; Li, Z.; Zhou, H.; Liu, L.; Wen, X.; Su, Z.; Li, X.; and Wang, G. 2026.
\newblock {IGFuse}: Interactive {3D} Gaussian Scene Reconstruction via
  Multi-Scans Fusion.
\newblock In \emph{Proc. {AAAI}}, volume~40, 4932--4940.

\bibitem[{Huang et~al.(2026{\natexlab{a}})Huang, Han, Ye, Pan, and
  Hauser}]{sparcs}
Huang, W.-C.; Han, J.; Ye, X.; Pan, Z.; and Hauser, K. 2026{\natexlab{a}}.
\newblock Simulation-Ready Cluttered Scene Estimation via Physics-aware Joint
  Shape and Pose Optimization.
\newblock In \emph{Proc. {RSS}}.

\bibitem[{Huang et~al.(2026{\natexlab{b}})Huang, Sun, Delitzas, Chen, and
  Pollefeys}]{react3d}
Huang, Z.; Sun, B.; Delitzas, A.; Chen, J.; and Pollefeys, M.
  2026{\natexlab{b}}.
\newblock {REACT3D}: Recovering Articulations for Interactive Physical {3D}
  Scenes.
\newblock \emph{IEEE Robotics and Automation Letters}, 11(5): 5954--5961.

\bibitem[{Huang et~al.(2025)Huang, Wu, Zhong, Zhao, Nie{\ss}ner, and
  Lasenby}]{litereality}
Huang, Z.; Wu, X.; Zhong, F.; Zhao, H.; Nie{\ss}ner, M.; and Lasenby, J. 2025.
\newblock {LiteReality}: Graphics-Ready {3D} Scene Reconstruction from {RGB-D}
  Scans.
\newblock In \emph{Proc. {NeurIPS}}, volume~38, 162794--162827.

\bibitem[{Jiang et~al.(2026)Jiang, Chang, Qiu, Liang, Ji, Zhu, Dong, Zou, and
  Wang}]{gsworld}
Jiang, G.; Chang, H.; Qiu, R.-Z.; Liang, Y.; Ji, M.; Zhu, J.; Dong, Z.; Zou,
  X.; and Wang, X. 2026.
\newblock {GSWorld}: Closed-Loop Photorealistic Simulation Suite for Robot
  Manipulation.
\newblock In \emph{Proc. {ICRA}}, 384--391.

\bibitem[{Jiang, Hsu, and Zhu(2022)}]{ditto}
Jiang, Z.; Hsu, C.-C.; and Zhu, Y. 2022.
\newblock {Ditto}: Building Digital Twins of Articulated Objects From
  Interaction.
\newblock In \emph{Proc. {CVPR}}, 5616--5626.

\bibitem[{Jin et~al.(2026)Jin, Che, Li, Zhao, Wu, Zhang, Zhao, Liu, Zhang, Ju,
  Tian, Xue, and Tang}]{artvip}
Jin, Z.; Che, Z.; Li, T.; Zhao, Z.; Wu, K.; Zhang, Y.; Zhao, Y.; Liu, Z.;
  Zhang, Q.; Ju, X.; Tian, J.; Xue, Y.; and Tang, J. 2026.
\newblock {ArtVIP}: Articulated Digital Assets of Visual Realism, Modular
  Interaction, and Physical Fidelity for Robot Learning.
\newblock In \emph{Proc. {ICLR}}, 75272--75301.

\bibitem[{Kerbl et~al.(2023)Kerbl, Kopanas, Leimk{\"u}hler, and
  Drettakis}]{kerbl3dgs}
Kerbl, B.; Kopanas, G.; Leimk{\"u}hler, T.; and Drettakis, G. 2023.
\newblock {3D} Gaussian Splatting for Real-Time Radiance Field Rendering.
\newblock \emph{ACM Transactions on Graphics}, 42(4): 139:1--139:14.

\bibitem[{Kolve et~al.(2017)Kolve, Mottaghi, Han, VanderBilt, Weihs, Herrasti,
  Deitke, Ehsani, Gordon, Zhu, Kembhavi, Gupta, and Farhadi}]{ai2thor}
Kolve, E.; Mottaghi, R.; Han, W.; VanderBilt, E.; Weihs, L.; Herrasti, A.;
  Deitke, M.; Ehsani, K.; Gordon, D.; Zhu, Y.; Kembhavi, A.; Gupta, A.; and
  Farhadi, A. 2017.
\newblock {AI2-THOR}: An Interactive {3D} Environment for Visual {AI}.
\newblock arXiv:1712.05474.

\bibitem[{Le et~al.(2025)Le, Xie, Liang, Wang, Yang, Ma, Vedder, Krishna,
  Jayaraman, and Eaton}]{articulateanything}
Le, L.; Xie, J.; Liang, W.; Wang, H.-J.; Yang, Y.; Ma, Y.~J.; Vedder, K.;
  Krishna, A.; Jayaraman, D.; and Eaton, E. 2025.
\newblock {Articulate-Anything}: Automatic Modeling of Articulated Objects via
  a Vision-Language Foundation Model.
\newblock In \emph{Proc. {ICLR}}, 17578--17602.

\bibitem[{Lee et~al.(2026)Lee, Baik, Kim, Kim, Cha, and Joo}]{simuscene}
Lee, I.; Baik, S.; Kim, S.; Kim, H.; Cha, H.; and Joo, H. 2026.
\newblock {SimuScene}: Simulation-Ready Compositional {3D} Scene Reconstruction
  from a Single Image.
\newblock In \emph{Proc. {NeurIPS}}.

\bibitem[{Li et~al.(2024)Li, Li, Zhang, Zhang, Jia, Wang, Fan, Tseng, and
  Wang}]{robogsim}
Li, X.; Li, J.; Zhang, Z.; Zhang, R.; Jia, F.; Wang, T.; Fan, H.; Tseng, K.-K.;
  and Wang, R. 2024.
\newblock {RoboGSim}: A {Real2Sim2Real} Robotic Gaussian Splatting Simulator.
\newblock arXiv:2411.11839.

\bibitem[{Lim et~al.(2025)Lim, Kim, Shin, Shi, Vizzo, Myung, Park, and
  Carlone}]{kissmatcher}
Lim, H.; Kim, D.; Shin, G.; Shi, J.; Vizzo, I.; Myung, H.; Park, J.; and
  Carlone, L. 2025.
\newblock {KISS-Matcher}: Fast and Robust Point Cloud Registration Revisited.
\newblock In \emph{Proc. {ICRA}}, 11104--11111.

\bibitem[{Liu, Mahdavi-Amiri, and Savva(2023)}]{paris}
Liu, J.; Mahdavi-Amiri, A.; and Savva, M. 2023.
\newblock {PARIS}: Part-level Reconstruction and Motion Analysis for
  Articulated Objects.
\newblock In \emph{Proc. {ICCV}}, 352--363.

\bibitem[{Liu et~al.(2022)Liu, Wang, Li, and Ji}]{catre}
Liu, X.; Wang, G.; Li, Y.; and Ji, X. 2022.
\newblock {CATRE}: Iterative Point Clouds Alignment for Category-Level Object
  Pose Refinement.
\newblock In \emph{Proc. {ECCV}}, 499--516.

\bibitem[{Lyu et~al.(2026)Lyu, Li, Kundu, Tsai, and Yang}]{gaga}
Lyu, W.; Li, X.; Kundu, A.; Tsai, Y.-H.; and Yang, M.-H. 2026.
\newblock {Gaga}: Group Any Gaussians via {3D}-aware Memory Bank.
\newblock \emph{Transactions on Machine Learning Research}.

\bibitem[{Ma et~al.(2026)Ma, Wang, Ugrinovic, Litman, and Kitani}]{rest3d}
Ma, X.; Wang, J.; Ugrinovic, N.; Litman, Y.; and Kitani, K. 2026.
\newblock {REST3D}: Reconstructing Physically Stable {3D} Scenes from a Single
  Image.
\newblock In \emph{Proc. {SIGGRAPH Asia}}, 1--12.

\bibitem[{Makoviychuk et~al.(2021)Makoviychuk, Wawrzyniak, Guo, Lu, Storey,
  Macklin, Hoeller, Rudin, Allshire, Handa, and State}]{isaacgym}
Makoviychuk, V.; Wawrzyniak, L.; Guo, Y.; Lu, M.; Storey, K.; Macklin, M.;
  Hoeller, D.; Rudin, N.; Allshire, A.; Handa, A.; and State, G. 2021.
\newblock {Isaac Gym}: High Performance {GPU} Based Physics Simulation for
  Robot Learning.
\newblock In \emph{Proc. {NeurIPS} Datasets and Benchmarks Track}, volume~1.

\bibitem[{Mao et~al.(2025)Mao, Zhong, Fang, Zheng, Tang, Zhu, Tan, and
  Zhou}]{spatiallm}
Mao, Y.; Zhong, J.; Fang, C.; Zheng, J.; Tang, R.; Zhu, H.; Tan, P.; and Zhou,
  Z. 2025.
\newblock {SpatialLM}: Training Large Language Models for Structured Indoor
  Modeling.
\newblock In \emph{Proc. {NeurIPS}}, volume~38, 45165--45195.

\bibitem[{Meng et~al.(2026)Meng, Wu, Zhang, and Xie}]{scenegen}
Meng, Y.; Wu, H.; Zhang, Y.; and Xie, W. 2026.
\newblock {SceneGen}: Single-Image {3D} Scene Generation in One Feedforward
  Pass.
\newblock In \emph{Proc. {3DV}}, 543--553.

\bibitem[{Miao et~al.(2026)Miao, Wei, Ge, Sun, Gao, Zhu, Wang, Tang, Xiao,
  Tang, and Li}]{sage3d}
Miao, B.; Wei, R.; Ge, Z.; Sun, X.; Gao, S.; Zhu, J.; Wang, R.; Tang, S.; Xiao,
  J.; Tang, R.; and Li, J. 2026.
\newblock Towards Physically Executable {3D} Gaussian for Embodied Navigation.
\newblock In \emph{Proc. {ICLR}}, 22945--22965.

\bibitem[{Ni et~al.(2025)Ni, Liu, Lu, Zhou, Zhu, Chen, and Huang}]{dprecon}
Ni, J.; Liu, Y.; Lu, R.; Zhou, Z.; Zhu, S.-C.; Chen, Y.; and Huang, S. 2025.
\newblock Decompositional Neural Scene Reconstruction with Generative Diffusion
  Prior.
\newblock In \emph{Proc. {CVPR}}, 6022--6033.

\bibitem[{Qureshi et~al.(2025)Qureshi, Garg, Yandun, Held, Kantor, and
  Silwal}]{splatsim}
Qureshi, M.~N.; Garg, S.; Yandun, F.; Held, D.; Kantor, G.; and Silwal, A.
  2025.
\newblock {SplatSim}: Zero-Shot {Sim2Real} Transfer of {RGB} Manipulation
  Policies Using Gaussian Splatting.
\newblock In \emph{Proc. {ICRA}}, 6502--6509.

\bibitem[{Rusu, Blodow, and Beetz(2009)}]{fpfh}
Rusu, R.~B.; Blodow, N.; and Beetz, M. 2009.
\newblock Fast Point Feature Histograms ({FPFH}) for {3D} Registration.
\newblock In \emph{Proc. {ICRA}}, 3212--3217.

\bibitem[{Savva et~al.(2019)Savva, Kadian, Maksymets, Zhao, Wijmans, Jain,
  Straub, Liu, Koltun, Malik, Parikh, and Batra}]{habitat}
Savva, M.; Kadian, A.; Maksymets, O.; Zhao, Y.; Wijmans, E.; Jain, B.; Straub,
  J.; Liu, J.; Koltun, V.; Malik, J.; Parikh, D.; and Batra, D. 2019.
\newblock {Habitat}: A Platform for Embodied {AI} Research.
\newblock In \emph{Proc. {ICCV}}, 9338--9346.

\bibitem[{{SpatialVerse Research Team, Manycore Tech Inc.}(2025)}]{interiorgs}
{SpatialVerse Research Team, Manycore Tech Inc.} 2025.
\newblock {InteriorGS}: A {3D} Gaussian Splatting Dataset of Semantically
  Labeled Indoor Scenes.
\newblock \url{https://huggingface.co/datasets/spatialverse/InteriorGS}.

\bibitem[{Torne et~al.(2024)Torne, Simeonov, Li, Chan, Chen, Gupta, and
  Agrawal}]{rialto}
Torne, M.; Simeonov, A.; Li, Z.; Chan, A.; Chen, T.; Gupta, A.; and Agrawal, P.
  2024.
\newblock Reconciling Reality through Simulation: A Real-to-Sim-to-Real
  Approach for Robust Manipulation.
\newblock In \emph{Proc. {RSS}}.

\bibitem[{Wei et~al.(2022)Wei, Liu, Ling, and Su}]{coacd}
Wei, X.; Liu, M.; Ling, Z.; and Su, H. 2022.
\newblock Approximate Convex Decomposition for {3D} Meshes with Collision-Aware
  Concavity and Tree Search.
\newblock \emph{ACM Transactions on Graphics}, 41(4): 42:1--42:18.

\bibitem[{Xia et~al.(2026)Xia, Zhu, Wang, Liu, Zhang, and Duan}]{simrecon}
Xia, C.; Zhu, K.; Wang, Z.; Liu, F.; Zhang, Z.; and Duan, Y. 2026.
\newblock {SimRecon}: {SimReady} Compositional Scene Reconstruction from Real
  Videos.
\newblock In \emph{Proc. {CVPR}}, 42452--42463.

\bibitem[{Xia et~al.(2025{\natexlab{a}})Xia, Lin, Hsu, Leboutet, Gao,
  Paulitsch, Ummenhofer, and Wang}]{holoscene}
Xia, H.; Lin, C.-H.; Hsu, H.-Y.; Leboutet, Q.; Gao, K.; Paulitsch, M.;
  Ummenhofer, B.; and Wang, S. 2025{\natexlab{a}}.
\newblock {HoloScene}: Simulation-Ready Interactive {3D} Worlds from a Single
  Video.
\newblock In \emph{Proc. {NeurIPS}}, volume~38, 32501--32524.

\bibitem[{Xia et~al.(2024)Xia, Lin, Ma, and Wang}]{video2game}
Xia, H.; Lin, Z.-H.; Ma, W.-C.; and Wang, S. 2024.
\newblock {Video2Game}: Real-time, Interactive, Realistic and
  Browser-Compatible Environment from a Single Video.
\newblock In \emph{Proc. {CVPR}}, 4578--4588.

\bibitem[{Xia et~al.(2025{\natexlab{b}})Xia, Su, Memmel, Jain, Yu,
  Mbiziwo-Tiapo, Farhadi, Gupta, Wang, and Ma}]{drawer}
Xia, H.; Su, E.; Memmel, M.; Jain, A.; Yu, R.; Mbiziwo-Tiapo, N.; Farhadi, A.;
  Gupta, A.; Wang, S.; and Ma, W.-C. 2025{\natexlab{b}}.
\newblock {DRAWER}: Digital Reconstruction and Articulation With Environment
  Realism.
\newblock In \emph{Proc. {CVPR}}, 21771--21782.

\bibitem[{Xie et~al.(2025)Xie, Liu, Peng, Wu, and Zhou}]{vid2sim}
Xie, Z.; Liu, Z.; Peng, Z.; Wu, W.; and Zhou, B. 2025.
\newblock {Vid2Sim}: Realistic and Interactive Simulation from Video for Urban
  Navigation.
\newblock In \emph{Proc. {CVPR}}, 1581--1591.

\bibitem[{Xu et~al.(2026)Xu, Zhang, Dong, Gao, and Tan}]{rescene}
Xu, H.; Zhang, L.; Dong, D.; Gao, Y.; and Tan, X. 2026.
\newblock {ReScene}: Structured Indoor Scene Reconstruction from Multi-View
  Captures.
\newblock arXiv:2606.28060.

\bibitem[{Yang, Shi, and Carlone(2021)}]{teaser}
Yang, H.; Shi, J.; and Carlone, L. 2021.
\newblock {TEASER}: Fast and Certifiable Point Cloud Registration.
\newblock \emph{IEEE Transactions on Robotics}, 37(2): 314--333.

\bibitem[{Yang et~al.(2024)Yang, Jia, Zhi, and Huang}]{physcene}
Yang, Y.; Jia, B.; Zhi, P.; and Huang, S. 2024.
\newblock {PhyScene}: Physically Interactable {3D} Scene Synthesis for Embodied
  {AI}.
\newblock In \emph{Proc. {CVPR}}, 16262--16272.

\bibitem[{Yang et~al.(2026)Yang, Luo, Gan, Hao, Lu, Yan, Lyu, and
  Xu}]{codeasroom}
Yang, Y.; Luo, Z.; Gan, W.; Hao, J.; Lu, J.; Yan, J.; Lyu, Z.; and Xu, X. 2026.
\newblock {Code-as-Room}: Generating {3D} Rooms from Top-Down View Images via
  Agentic Code Synthesis.
\newblock arXiv:2605.18451.

\bibitem[{Yang et~al.(2025)Yang, Yang, Dong, Cao, Cui, Ma, Cui, and
  Bao}]{instascene}
Yang, Z.; Yang, B.; Dong, W.; Cao, C.; Cui, L.; Ma, Y.; Cui, Z.; and Bao, H.
  2025.
\newblock {InstaScene}: Towards Complete {3D} Instance Decomposition and
  Reconstruction from Cluttered Scenes.
\newblock In \emph{Proc. {ICCV}}, 7771--7781.

\bibitem[{Ye et~al.(2024)Ye, Danelljan, Yu, and Ke}]{gaussiangrouping}
Ye, M.; Danelljan, M.; Yu, F.; and Ke, L. 2024.
\newblock Gaussian Grouping: Segment and Edit Anything in {3D} Scenes.
\newblock In \emph{Proc. {ECCV}}, 162--179.

\bibitem[{Yu et~al.(2025)Yu, Jia, Chen, Yang, Li, Su, Li, Li, Liang, Zhu, Liu,
  and Huang}]{metascenes}
Yu, H.; Jia, B.; Chen, Y.; Yang, Y.; Li, P.; Su, R.; Li, J.; Li, Q.; Liang, W.;
  Zhu, S.-C.; Liu, T.; and Huang, S. 2025.
\newblock {MetaScenes}: Towards Automated Replica Creation for Real-world {3D}
  Scans.
\newblock In \emph{Proc. {CVPR}}, 1667--1679.

\bibitem[{Yue et~al.(2023)Yue, Kontogianni, Schindler, and
  Engelmann}]{roomformer}
Yue, Y.; Kontogianni, T.; Schindler, K.; and Engelmann, F. 2023.
\newblock Connecting the Dots: Floorplan Reconstruction Using Two-Level
  Queries.
\newblock In \emph{Proc. {CVPR}}, 845--854.

\bibitem[{Zhang et~al.(2026)Zhang, Yan, Liang, Xu, Sun, Zhang, Xu, Yang, Wang,
  Jin, and Zhang}]{gase}
Zhang, J.; Yan, Y.; Liang, C.; Xu, N.; Sun, S.; Zhang, Q.; Xu, Y.; Yang, Y.;
  Wang, Y.; Jin, Q.; and Zhang, Z. 2026.
\newblock {GASE}: Gaussian Splatting-Based Automated System for Reconstructing
  Embodied-Simulation Environments.
\newblock arXiv:2606.17520.

\bibitem[{Zhang et~al.(2024)Zhang, Zhang, Di, Manhardt, Liu, Tombari, and
  Ji}]{kpred}
Zhang, R.; Zhang, C.; Di, Y.; Manhardt, F.; Liu, X.; Tombari, F.; and Ji, X.
  2024.
\newblock {KP-RED}: Exploiting Semantic Keypoints for Joint {3D} Shape
  Retrieval and Deformation.
\newblock In \emph{Proc. {CVPR}}, 20540--20550.

\bibitem[{Zhang et~al.(2023)Zhang, Zhang, Wang, Jiao, Han, Zhu, Zhu, and
  Liu}]{partlevel}
Zhang, Z.; Zhang, L.; Wang, Z.; Jiao, Z.; Han, M.; Zhu, Y.; Zhu, S.-C.; and
  Liu, H. 2023.
\newblock Part-level Scene Reconstruction Affords Robot Interaction.
\newblock In \emph{Proc. {IROS}}, 11178--11185.

\bibitem[{Zhao et~al.(2025{\natexlab{a}})Zhao, Wang, Zhao, Fei, Wang, Long, and
  Zou}]{simanything}
Zhao, H.; Wang, H.; Zhao, X.; Fei, H.; Wang, H.; Long, C.; and Zou, H.
  2025{\natexlab{a}}.
\newblock {PhysSplat}: Efficient Physics Simulation for {3D} Scenes via
  {MLLM}-Guided Gaussian Splatting.
\newblock In \emph{Proc. {ICCV}}, 5242--5252.

\bibitem[{Zhao et~al.(2025{\natexlab{b}})Zhao, Zhuo, Chen, and Ma}]{sam2object}
Zhao, J.; Zhuo, J.; Chen, J.; and Ma, H. 2025{\natexlab{b}}.
\newblock {SAM2Object}: Consolidating View Consistency via {SAM2} for Zero-Shot
  {3D} Instance Segmentation.
\newblock In \emph{Proc. {CVPR}}, 19325--19334.

\bibitem[{Zhao et~al.(2025{\natexlab{c}})Zhao, Weng, Bauer, and
  Song}]{real2code}
Zhao, M.; Weng, Y.; Bauer, D.; and Song, S. 2025{\natexlab{c}}.
\newblock {Real2Code}: Reconstruct Articulated Objects via Code Generation.
\newblock In \emph{Proc. {ICLR}}, 668--686.

\bibitem[{Zhou et~al.(2026)Zhou, Li, Lyu, Song, Huang, Zheng, Rupprecht,
  Vedaldi, and Wu}]{articraft}
Zhou, M.; Li, R.; Lyu, X.; Song, Z.; Huang, Z.; Zheng, C.; Rupprecht, C.;
  Vedaldi, A.; and Wu, S. 2026.
\newblock {Articraft}: An Agentic System for Scalable Articulated {3D} Asset
  Generation.
\newblock In \emph{Proc. {NeurIPS}}.

\end{thebibliography}

\clearpage
\appendix

\section{Scene Structure Details}\label{app:structure}

\noindent\textbf{Density projection and predictor.}
Gaussians are importance-sampled by opacity and scale and projected into a
normalized top-down density map, from which a RoomFormer-style
predictor~\citep{roomformer} recovers room polygons. All 10 held-out
InteriorGS scenes (the 2 Table~\ref{tab:structure}(a) parsing scenes plus 8
additional scenes) are excluded from predictor training.

\noindent\textbf{Floor estimation.}
The floor is estimated from the low-elevation band with the widest
horizontal support; walls and floors become fixed collision geometry.

\noindent\textbf{Wall-line correction tool.}
Wall-line correction (requiring only seconds per room) is the only manual
input; subsequent conversion is automatic.

\section{Agentic Parsing Details}\label{app:parsing}

\noindent\textbf{Model configuration.}
All VLM stages use GPT-5.5 with high reasoning effort; SAM~3~\citep{sam3}
verifies proposals with masks. The procedure is inference-time only: it
changes neither model weights nor its fixed control flow.
All calls use a 180\,s timeout, and at most four attempts
per call under exponential backoff; the mask-critique loop is bounded at two
rounds per cluster.

\noindent\textbf{Prompts.}
The four parser stages are prompt-driven; the verbatim prompt texts are
provided in the released code and prompt package. \emph{View filtering}
receives the numbered renders of one 3D point cluster and returns a
cluster-level discard decision, an object confidence, structure and
fragmentation flags, and a per-view keep/score list; clusters and views
scoring below 0.45 are discarded. \emph{Open-vocabulary proposal} returns
the clearest view index and the independent objects present, each with a
generic name, an instance count, and two to four English candidate concepts
ordered specific to generic; umbrella words and bare part words are
forbidden, since the segmenter merges neighboring furniture under vague
labels and splits materials under part labels. \emph{Mask critique}
compares a clear render against the current mask overlay and returns missing
objects and wrongly covered regions. \emph{Typing} buckets the scene's
label vocabulary into \{articulated, static, other, drop\} in one call.

\noindent\textbf{Voting and lifting rule.}
A point votes only when its projected and rendered depths agree; contested
points go to the smaller supported label.

\noindent\textbf{Complete typing rule.}
Static and dynamic instances are single rigid bodies differing in mobility;
articulated instances retain joints and limits; built-in instances merge
their shell into the architecture while exporting openable parts. An
openable cabinet is articulated when free-standing but built-in when
embedded in a wall; room doors remain articulated and are located through
their doorways. A typing error degrades conservatively: an articulated
object typed as rigid remains loadable but loses articulation.
The complete mapping is deterministic given the VLM buckets: articulated
becomes built-in on the perimeter branch and articulated in the interior;
static maps to static; other maps to dynamic; drop is removed. Fixed
exception lists override the buckets: doors and door leaves are always
articulated and door frames are dropped; large free-standing appliances on
the perimeter (refrigerators, freezers, vending machines, washers, dryers,
dishwashers, wine coolers) stay articulated rather than built-in;
wall-mounted controls (thermostats, switches, smoke detectors, intercoms)
are static; air conditioners are dynamic; water dispensers are articulated;
detached tabletop surfaces are dynamic.

\noindent\textbf{Parser component ablations (5 evaluation rooms).}
Matching is Hungarian one-to-one 3D point-set IoU$\geq$0.25 against 60
manually segmented reference instances (PLY coordinates quantized at
$10^{-5}$\,m; per-room counts 27/16/4/7/6); 59 of these participate in
physical assembly (one laptop instance is excluded). Removing contextual
typing falls back to category-only routing; its nine routed-recall losses
are fully enumerable: all seven built-ins are misrouted to articulated, one
articulated instance to static, and one articulated leaf is dropped. The
critique contrast re-runs the five interior clusters with perimeter outputs
frozen on both arms and is scored on their 21 references: matched instances
20/21 $\to$ 19/21, F1 95.2 $\to$ 90.5, matched mIoU 99.4 $\to$ 95.5.
Table~\ref{tab:app-roles} reports per-role scores.

\begin{table}[t]
\centering
\small
\setlength{\tabcolsep}{3pt}
\begin{tabular*}{\columnwidth}{@{\extracolsep{\fill}}lccc@{}}
\toprule
Role & Context-aware F1 & Category-only F1 & TP/FP/FN \\
\midrule
Static      & 100.0 & 66.7 & 1/1/0 \\
Dynamic     & 93.2  & 93.2 & 34/0/5 \\
Articulated & 55.6  & 26.1 & 3/7/10 \\
Built-in    & 100.0 & 0.0  & 0/0/7 \\
\midrule
Macro-F1    & 87.2  & 46.5 & -- \\
\bottomrule
\end{tabular*}
\caption{Per-role typing scores in the parser ablation; TP/FP/FN are under
category-only routing.}
\label{tab:app-roles}
\end{table}

\section{Rebuilding Details}\label{app:rebuild}

\noindent\textbf{Rigid route.}
A VLM selects a clear orbit view and synthesizes an occlusion-free image
constrained to preserve visible structure; SAM~3D~Objects~\citep{sam3d}
converts it into a closed mesh and object Gaussians. Anchoring follows
Eq.~\eqref{eq:transform} with candidates from
KISS-Matcher, FPFH, and TEASER~\citep{kissmatcher,fpfh,teaser}, ranked by
residual under bounded refinement; CoACD~\citep{coacd} supplies convex
collision proxies. VLM estimates initialize mass, material, and friction;
inertia follows from the transformed mesh.
The synthesis prompt pins the exact part counts observed in the views and
forbids adding, removing, or rearranging parts, to discourage completion from
inventing unobserved structure. CoACD runs at concavity threshold 0.05. The mass, material, and
friction estimation prompts ship in the released code and prompt package.

\noindent\textbf{Articulated route.}
Articraft~\citep{articraft} is extended with measured-dimension conditioning
and a per-iteration appearance-verification loop against the frontal
observation; anchoring estimates only yaw and translation, with no
post-scaling. Room doors use the fitted doorway; the observed leaf
determines hinge side, pose, and opening angle. Low-confidence quantities
retain their default states.

\noindent\textbf{Built-in route.}
The facade is rendered as an orthographic elevation and parsed in two
passes: semantic bands, then single doors, paired doors, and drawers with
hinge sides and pairings. Masks project onto the fitted facade plane as
metric world-frame quadrilaterals; a procedural generator creates the static
shell and independently actuated parts, with front textures baked from the
capture.
The two-pass elevation prompts ship in the released code and prompt package.

\noindent\textbf{Background recomposition.}
Furniture-covered floors are re-textured by an image editor to a
furniture-free tileable texture matched to the original top view, rasterized
into floor Gaussians clipped to the room polygon.
The editor is gpt-image-2 at $1024\times1024$, prompted to produce a
clean, seamless, tileable top-down floor texture matching the reference
material while removing furniture, walls, shadows, and labels.

\section{Physical Assembly Details}\label{app:assembly}

A support graph links each object to the floor or a larger object below it
and orders correction from supporters to supported objects; assembly snaps
each object to its support, then the XY contact solver separates residual
penetration along contact normals. Walls, room doors, built-ins, and static
instances remain fixed; other objects adjust only within their support
footprints.
A support link is created when an object's bottom lies within 6\,cm of a
candidate support top (10\,cm for the floor), and snapping seats the object
on its support with a 5\,mm default clearance. De-penetration iterates
displacement steps with relaxation factor 0.8, each step capped at the
deepest current penetration, and terminates when the maximum penetration
falls below 0.1\,mm or after 400 iterations. Fitted doorway openings add
4\,cm of clearance on each side and 5\,cm above the door top.

\section{Evaluation Protocol Details}\label{app:protocol}

\noindent\textbf{Pose annotation.}
Ground truth comprises category- and size-stratified manual oriented boxes;
pose is measured after assembly, in the capture frame, without post
alignment. Evaluation frames are held out from the input 3DGS optimization.

\noindent\textbf{Matching rule.}
Matching is one-to-one at IoU$\geq$0.25; mIoU is over matched pairs.

\noindent\textbf{Failure rules.}
A prediction with no one-to-one match at IoU$\geq$0.25 counts as a false
positive and an unmatched annotation as a false negative, so over- and
under-segmentation are penalized in both precision and recall; conditional
pose errors are computed only over matched pairs.

\noindent\textbf{Baseline reproductions.}
Code-as-Room runs its full code from a top-down view per room. SceneGen runs
its full code from a single image per room; we annotate the per-object masks
it requires. SimRecon releases no asset-generation or export code, so that
stage is reproduced with the same SAM and 3D-generation pipeline as RISC-3D;
HoloScene's recognition and segmentation module is reproduced from the
paper.

\noindent\textbf{Diagnostic criteria (Table~\ref{tab:ablation}).}
Settled requires at most 2\,mm translation and 1$^\circ$ rotation in the
last 0.5\,s of an 8\,s rollout; $+$sup.\ additionally requires
intended-support contact for at least 80\% of that window and at least 50\%
vertical load share. The articulated self-collision diagnostic samples 24
evenly spaced configurations per joint, including endpoints, and passes at
$\leq$5\,mm added self-penetration. The 21-joint cohort excludes six
non-built-in joints belonging to two sink instances and one doorway asset
(two joints each).
Rollouts use MuJoCo 3.6.0 with the Newton solver and implicit-fast
integrator, at least 100 solver iterations, and a timestep of at most
0.002\,s. Each object starts from its exported pose with zero velocity and
zero controls, and every dynamic outcome derives from a single rollout.
Beyond the rest criterion, an object fails if its root translates more than
50\,mm or rotates more than 10$^\circ$ from initialization, drops more
than 50\,mm, or breaches the floor by more than 5\,mm. Support retention
uses a $10^{-6}$\,N vertical-force threshold. Pass boundaries are
inclusive; all thresholds were frozen before any outcome was computed.
Paired ablation contrasts in Table~\ref{tab:ablation} use the same object
pairs throughout, with 10{,}000 fixed-seed object-bootstrap resamples on
unrounded values.

\section{Additional Quantitative Details}\label{app:perscene}

\noindent\textbf{Baseline pose, shared-background, and physical comparisons.}
Table~\ref{tab:app-pose} compares RISC-3D against all four scene-conversion
baselines on the 7 self-captured evaluation scenes (196 annotated objects)
under the Table~\ref{tab:structure}(b) matching protocol. Under the
Table~\ref{tab:appearance} scene-level similarity alignment, baseline match
rates span 16.3--74.5\% with 132.5--279.3\,cm mean translation error, whereas
RISC-3D matches 83.2\% (163/196) at 5.29\,cm without alignment. Compositing
the four baselines' reconstructed objects onto RISC-3D's retained 3DGS
background yields 10.60--12.19\,dB foreground PSNR, compared to 15.29\,dB for
RISC-3D (and 14.91\,dB for \emph{Objects only}). Under the
Table~\ref{tab:function}(b) MuJoCo rollout protocol (baselines evaluated in
their own rooms with default parameters), the four baselines achieve
21.7--61.9\% gravity stability, 24--114\,mm penetration, and 0 free-standing
articulated joints, versus 98.1\% stability and 2.2\,mm penetration for
RISC-3D.

\begin{table}[t]
\centering
\small
\setlength{\tabcolsep}{3pt}
\begin{tabular*}{\columnwidth}{@{\extracolsep{\fill}}llcc@{}}
\toprule
Method & Alignment & \shortstack{Match\\(\%)$\uparrow$} & \shortstack{Trans.\\(cm)$\downarrow$} \\
\midrule
SimRecon$^{\ddagger}$  & Scene-level & 43.4 & 132.5 \\
HoloScene$^{\dagger}$  & Scene-level & 74.5 & 132.8 \\
Code-as-Room           & Scene-level & 27.0 & 186.8 \\
SceneGen               & Scene-level & 16.3 & 279.3 \\
\textbf{RISC-3D (Ours)} & None       & \textbf{83.2} & \textbf{5.29} \\
\bottomrule
\end{tabular*}
\caption{Metric pose comparison on the 7 self-captured evaluation scenes
(196 annotated objects). Baselines receive one scene-level similarity
alignment (as in Table~\ref{tab:appearance}); RISC-3D is evaluated directly
in the capture frame without alignment. Superscripts denote supplied stages as
in Table~\ref{tab:appearance} (Sec.~\ref{sec:data}).}
\label{tab:app-pose}
\end{table}

\begin{table}[t]
\centering
\small
\setlength{\tabcolsep}{3pt}
\begin{tabular*}{\columnwidth}{@{\extracolsep{\fill}}lcc@{}}
\toprule
Configuration & Rest CD\,$\downarrow$ & Opened CD\,$\downarrow$ \\
\midrule
Vanilla Articraft          & 0.049 & 0.061 \\
$+$ Appearance verification & 0.041 & -- \\
$+$ Dimension conditioning  & 0.029 & -- \\
\textbf{Both (RISC-3D)}    & \textbf{0.018} & \textbf{0.026} \\
\bottomrule
\end{tabular*}
\caption{Articulated reconstruction ablation on 20 ArtVIP~\citep{artvip}
objects with ground-truth joints, isolating our additions over vanilla
Articraft~\citep{articraft}. ``--'' indicates single-component configurations
not separately evaluated in the opened state.}
\label{tab:app-artvip}
\end{table}

\noindent\textbf{Articulated generation ablation on ArtVIP.}
Table~\ref{tab:app-artvip} isolates appearance verification and measured-dimension
conditioning over vanilla Articraft~\citep{articraft} on 20 ArtVIP
objects~\citep{artvip} with ground-truth joints. Both additions reduce
rest-state Chamfer distance independently (0.049 $\to$ 0.041 and 0.029) and
combine to 0.018, while opened-state Chamfer distance drops from 0.061 to
0.026.

\noindent\textbf{Public-benchmark generalization (10 InteriorGS scenes).}
Running the full automatic RISC-3D pipeline on 10 held-out InteriorGS scenes
(62 rooms, 898 objects) attains 87.7\% parsing precision, 84.1\% recall,
4.34\,cm mean translation error, 98.3\% gravity stability, and 94.3\%
non-built-in joint sweep.

\noindent\textbf{Open-weight VLM parser ablation.}
On the Table~\ref{tab:ablation}(d) five-room subset (60 references),
replacing GPT-5.5 with open-weight Qwen3.8-27B achieves 45/60 routed recall
and 78.4\% F1, compared to 47/60 routed recall and 79.3\% F1 with GPT-5.5.

\noindent\textbf{End-to-end joint funnel and post-scaling joint composition.}
Across all 15 free-standing articulated assets (33 joints) in the 7
self-captured evaluation scenes, 1 asset is missed during parsing and 2
occluded assets are routed as rigid, leaving 27 evaluated joints; of these,
24/27 (88.9\%) sweep collision-free conditioned on routing
(Table~\ref{tab:function}(b)), yielding 24/33 (72.7\%) end-to-end sweep.
In the Table~\ref{tab:ablation}(c) post-scaling diagnostic (9 assets, 21
cohort joints), 12 joints are revolute and 9 are prismatic. Under per-axis
post-scaling, all 12/12 revolute joints preserve reference-range coverage
while prismatic joints drop to 4/9 (all five losses are prismatic, matching
the $v\to Sv$ analysis in Section~\ref{sec:digit}), anchors shift by
57.02\,mm, and the unscaled configuration retains a 14.49\% front-only
Seg.-AABB residual.

\section{Robot Deployment Details}\label{app:robot}

For each task we fine-tune $\pi_{0.5}$~\citep{pi05} on 50 teleoperated
demonstrations collected in the converted scene and deploy without
real-world adaptation; each task uses 10 simulation and 10 real trials.
Without fine-tuning, the pretrained $\pi_{0.5}$ base model achieves 0/30
(0\%) real-robot successes, compared to 18/30 (60\%) after fine-tuning in the
converted RISC-3D scenes.
Fine-tuning updates all parameters of the 3.6B-parameter $\pi_{0.5}$ base
model in bfloat16 with gradient checkpointing for 30{,}000 steps at an
effective batch size of 64 (16 per GPU on four A100 80\,GB GPUs) using the
LeRobot training stack, over the full 14-dimensional bimanual state and
action space with all camera streams.

\section{Hardware and Software}\label{app:cost}

The conversion pipeline runs on a single workstation with an Intel Core
i9-13900K CPU, one NVIDIA RTX 4090 GPU (24\,GB VRAM), 64\,GB system
memory, and Ubuntu 20.04.6; policy fine-tuning (Appendix~\ref{app:robot})
runs on four A100 80\,GB GPUs. The main pipeline uses Python 3.10.19 with PyTorch 2.11.0,
gsplat 1.5.3, MuJoCo 3.6.0, CoACD 1.0.7, trimesh 4.11.4, Open3D 0.19.0,
OpenCV 4.11.0, SciPy 1.15.2, and NumPy 2.2.6; segmentation runs in a
separate Python 3.12 environment. VLM calls use the OpenAI SDK 2.38.0.
GPT-5.5 was accessed through its API in June 2026.
SAM~3 and SAM~3D~Objects run through their official reference
implementations with their released weights, pinned as submodules in the
code release.

\end{document}